\documentclass{article}
\usepackage[preprint]{neurips_2026}
\usepackage[utf8]{inputenc}
\usepackage[T1]{fontenc}
\usepackage[hidelinks]{hyperref}
\usepackage{booktabs,amsfonts,amsmath,amssymb,amsthm,graphicx,microtype}
\newtheorem{proposition}{Proposition}
\theoremstyle{definition}
\newtheorem{definition}{Definition}
\newcommand{\op}[1]{\texttt{#1}}
\newcommand{\MAE}{\mathrm{MAE}}
\newcommand{\nmae}{\mathrm{nMAE}}
\title{Which Aggregation? Algebra--Architecture\\Alignment for Graph Learning on Circuits}
\author{Hyunmog Kim\\Independent Researcher\\\texttt{hyunmog2020@kaist.ac.kr}}
\begin{document}
\citestyle{plainnat}
\maketitle
\begin{abstract}
Can the local rules of a circuit guide aggregation in a graph neural network? We give sufficient conditions for implementing a recurrence and bound prediction error using local residuals. On controlled tasks, validation selects max for arrival time and a stabilized product for independent fan-in probabilities on all eight seeds. Hiding fan-in degree raises mean pooling error on weighted accumulation from 0.0069 to 0.0812 while sum stays near 0.004. On 13 mapped EPFL designs with OpenSTA labels scaled by training nodes alone, replacing forward mean with max in a timing network reduces error by 41.7\% when pooling test nodes and 20.0\% when weighting designs equally. A split sum/max reducer nearly matches the pooled error and has a lower sample mean with equal design weights. These are within-design results. On unseen designs, a calibrated path length can outperform neural sweeps even inside the training depth range. On simulated random circuits an analytic independence approximation beats every learned reducer for both static and toggle probabilities. Circuit rules help prioritize candidates, but their value depends on available inputs and the baseline used.
\end{abstract}

\section{Introduction}
Consider a gate with two inputs carrying the same message. A maximum returns one copy and a sum returns twice its value. A normalized attention layer can produce the same output whether it sees one copy or two. This small example has different consequences for timing, where the largest arrival after adding arc delay matters, and for accumulation, where two equal contributions must both count. It also tells us which ablation to run. If a degree feature lets a network reconstruct the missing count, a comparison with that feature present can conceal the distinction.

Circuit prediction combines local gate computation, global position in a netlist, and quantities available only at particular design stages. A single change in aggregation can therefore have several explanations. A network can recover a missing statistic from its inputs, use a proxy for an inaccessible dependency, or fit the typical position of a node without computing the recurrence. We ask when the choice of reducer predicts performance and how to distinguish these explanations.

Our study makes three contributions. First, we specify the full local computation required to implement a recurrence, including the update that passes information to the next gate. We derive a pathwise error bound that can be evaluated directly on predictions. Second, we compare fixed reductions, adaptive reductions, and per-seed validation search under a common training protocol. We test the role of multiplicity by removing just the fan-in feature and evaluate Boolean simulations with reconvergence. Third, we distinguish interpolation among nets of a known design from inference on an unseen design. We evaluate four library and mapping settings, then test neural predictors separately on unseen designs inside and beyond the training depth range.

\paragraph{Relation to prior work.}
Algorithmic alignment studies how a network's computation affects the ease of learning an algorithm \citep{xu2020what,xu2021extrapolate}. The dynamic programming view of GNNs \citep{dudzik2022dp} motivates our gate-by-gate analysis. Work on multiset expressivity \citep{xu2019gin} explains why normalized pooling can lose cardinality. Our question concerns finite training budgets for numerical targets. Identifying an exact construction gives a candidate to test. It supplies no guarantee about the optimizer, the learned state, or the ranking of trained networks.

\section{What it means to implement a circuit recurrence}
Let $G$ be a directed acyclic multigraph. Each occurrence of an incoming arc contributes once, even if several arcs share a source. Write $P(v)$ for this multiset of arcs. A source has value $b_v$. At any other node let
\begin{equation}\label{eq:local}
 y_v=F_v\big(x_v,\{\!\{(y_u,e_{uv}):uv\in P(v)\}\!\}\big).
\end{equation}
For a semiring recurrence the reduction has the form $\bigoplus_u (y_u\otimes w_{uv})$, optionally combined with a local term. Our timing proxy uses $\max_u(y_u+d_{uv})$. Weighted accumulation uses $c_v+\sum_u \alpha d_{uv}y_u$. Boolean gates use different functions for different gate types. Their probability rules require a separate independence assumption (Section~\ref{sec:logic}).

\begin{definition}[Exact alignment for a specified task and input domain]
A message-passing architecture admits an aligned computation if a single choice of parameters, state encoding $I$ and decoder $D$ satisfies the following conditions over that domain.
\begin{enumerate}
\item The decoder obeys $D(I(y))=y$. Sources initialize to $I(b_v)$ and retain that value. For every admissible local input, predecessor multiset and allowed receiving state $h$ at a ready node, the \emph{whole} update satisfies
\[
 U\left(h,x_v,A\{\!\{M(I(y_u),h,e_{uv}):uv\in P(v)\}\!\}\right)
 =I\left(F_v(x_v,\{\!\{(y_u,e_{uv}):uv\in P(v)\}\!\})\right).
\]
\item The schedule delivers correct predecessor states before the final required update. A topological sweep suffices. Synchronous recomputation with clamped sources and an update valid for every current state suffices after the longest path length.
\item At fixed receiver inputs, the aggregate must distinguish multisets requiring different outputs. Multiplicity matters exactly when changing it changes the required output.
\item Inputs at prediction time determine the target under the stated supervision model. Missing quantities and oracle normalizations must be identified separately.
\end{enumerate}
\end{definition}

Induction gives the encoded value at each ready node. Equality after decoding just the aggregate would let a constant update discard the answer. Requiring the encoded state also prevents hidden components invisible to today's decoder from corrupting tomorrow's message. The receiving state may depend only on the stated inputs and earlier computation.

For scalar states with identity encoding and decoding, timing takes $M=y+d$, $A=\max$ and $U=a$ for aggregate $a$. Accumulation takes $M=\alpha d y$, $A=\sum$ and $U=c+a$. These constructions assume the indicated arithmetic is available. We make no claim that a fitted residual network satisfies the identities. The reducer need not be unique. For positive factors, summing logs and exponentiating also computes a product.

\paragraph{Multiplicity and edge pairing.}
Duplicating every member of a multiset leaves a mean, a normalized positive weighted mean and a softmax-weighted sum unchanged if each copy receives the same score and message. A nonzero sum doubles. With fixed receiver features, no deterministic downstream update can separate these two inputs. Degree $k$ makes $k\,\mathrm{mean}(m_i)=\sum_i m_i$ available in principle. For nonuniform normalized weights one also needs the weight sum or another sufficient statistic, unless the network learns uniform weights and places the edge weighting inside the message.

Even sum can lose information. For affine messages $Wh_u+Be_{uv}+b$, summing retains $W\sum h_u+B\sum e_{uv}+kb$. For $w_i=\alpha d_i$, exchanging two edge weights leaves this statistic fixed while changing the desired weighted sum by $(w_1-w_2)(y_1-y_2)$. This is a local obstruction for the stated inputs. Additional layers, other features and correlations may help. A direct intervention on the message function would be needed to establish its causal contribution to a trained model's errors.

\section{Reach and error propagation}\label{sec:reach}
\begin{proposition}[Locality]
A synchronous $K$-round network with local inputs and incoming messages has identical outputs at $v$ for two instances with identical attributed incoming computation trees through $K$ hops. If their targets differ by $\Delta$, one absolute error is at least $|\Delta|/2$.
\end{proposition}
\begin{proof}
Each round adds at most one arc to the computation tree. Induction gives equal states at the root. Apply the triangle inequality to the two targets and their common prediction.
\end{proof}
A long path alone does not establish indistinguishability. Shortcuts, global features and precomputed level encodings can change the information available at a node. A topological sweep has linear work at fixed width and sequential depth equal to the longest dependency chain.

\begin{proposition}[Smooth maximum]
For $\beta>0$ and $k\ge1$, the excess of $\beta\log\sum_i \exp(x_i/\beta)$ over $\max_i x_i$ lies in $[0,\beta\log k]$. Replacing each maximum in the scalar timing recurrence by this expression adds at most $\beta\ell(v)\log k_{\max}$ at a node of longest-path level $\ell(v)$ with exact sources.
\end{proposition}
\begin{proof}
Subtract the maximum inside the exponential. The remaining sum lies between one and $k$. Monotonicity and the unit sup-norm Lipschitz constant of maximum give the result by induction.
\end{proof}
This statement concerns the scalar recurrence. A learned hidden-state log-sum-exp layer can change the effective scale through its encoder and decoder.

\begin{proposition}[Residual bound]\label{prop:res}
For any scalar predictions $p$, define
\[
 r_v=\begin{cases}|p_v-b_v| & v\text{ a source},\\
 |p_v-\max_{uv\in P(v)}(p_u+d_{uv})| &\text{otherwise}.
 \end{cases}
 \qquad B_v=r_v+\max_{uv\in P(v)} B_u,
\]
using zero for the empty maximum in $B$. Then $|p_v-y_v|\le B_v$. If source errors are at most $\delta$ and every internal residual is at most $\epsilon$, then $B_v\le\delta+\ell(v)\epsilon$.
\end{proposition}
\begin{proof}
Insert the reference update evaluated at predicted predecessors. Since $|\max_i a_i-\max_i b_i|\le\max_i|a_i-b_i|$, the error is at most $r_v+\max_u |p_u-y_u|$. Induct from the sources and sum along a maximizing path.
\end{proof}
The bound applies to any prediction vector, including one from a shallow model. Its usefulness depends on the residual sizes. A finite fitted exponent cannot test this inequality. For example $e_\ell=\epsilon\ell^2/L$ grows quadratically yet stays below $\epsilon\ell$ for $1\le\ell\le L$. A mean error on one-hop graphs also cannot replace a uniform bound over realized predecessor states.

\begin{figure}[t]
\centering\includegraphics[width=.99\linewidth]{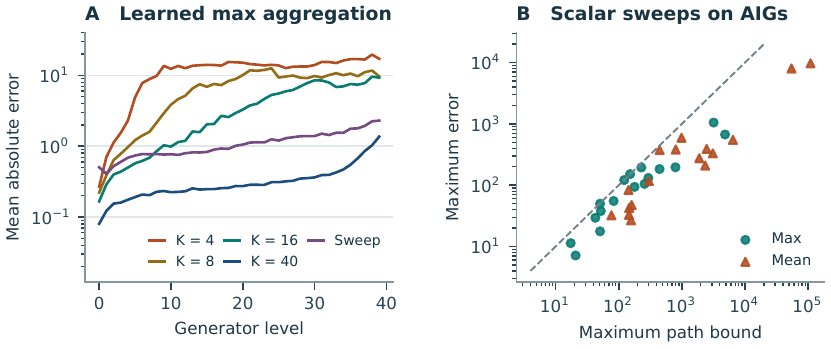}
\caption{Two distinct checks. Left, mean errors by generator level for tied-weight networks on synthetic DAGs with 40 levels, averaged over six seeds. Right, each point compares the maximum absolute error and maximum path bound on one held-out AIG for a calibrated scalar sweep (Section~\ref{sec:scalar}). The dashed line denotes equality.}
\label{fig:reach}
\end{figure}

\paragraph{Two checks at different resolutions.}
Figure~\ref{fig:reach}A shows that increasing the number of synchronous rounds delays the rise in average error. Skip edges mean that generator level and distance to an informative source can differ. We interpret the curves descriptively. For the separate scalar controls in Figure~\ref{fig:reach}B we compute each residual using the reference AIG delays and the control's predicted predecessors. On 249,116 nodes across 17 test designs, for each of four predictors, the largest positive value of $|p_v-y_v|-B_v$ was below $10^{-8}$ in double precision. This checks the implementation of the inequality. It gives no estimate of future residuals. Appendix~\ref{sec:depthprofile} checks the same bound on learned predictions and quantifies its slack.

\section{Controlled comparison}
\paragraph{Graphs and training.}
The main CPU experiment fixes 64 training, 16 validation and 32 test DAGs across seeds. Each graph has 8--16 levels of 12--28 nodes. A nonsource draws 1--4 incoming arcs with replacement. When possible, each arc skips the preceding level with probability 0.30. Delays are independent lognormal draws with log mean zero and log standard deviation 0.8. The timing and accumulation tasks share source and sink flags, log-transformed degrees, and $c_v\sim U[0.1,1]$ as inputs. Accumulation uses $\alpha=0.12$. The probability task supplies gate types and primary-input probabilities instead of $c_v$.

The probe encodes nodes, computes messages from source state, destination state and edge features, and applies a residual update and decoder. Each map uses two linear layers with a SiLU between them. The same parameters are used at every level of a forward sweep. Each candidate receives 450 epochs at most, identical splits and validation-based checkpoint selection. We report node-pooled mean absolute error (MAE) on the test graphs. Within a column all candidates predict the same targets. Absolute errors across columns have different units.

\begin{table}[t]
\caption{Test MAE across eight paired seeds, mean and 95\% Student intervals. The two search rows select by validation MSE within each seed from the first five or all nine candidates. The probability column uses the independence recurrence.}
\label{tab:adaptive}\centering\small
\begin{tabular}{lrrr}\toprule
Reducer & Arrival & Accumulation & Probability\\\midrule
Max & 0.1192$\pm$0.0149 & 0.0238$\pm$0.0004 & 0.0385$\pm$0.0028 \\
Sum & 1.1252$\pm$0.0244 & 0.0081$\pm$0.0007 & 0.0295$\pm$0.0019 \\
Mean & 1.4846$\pm$0.0428 & 0.0104$\pm$0.0007 & 0.0446$\pm$0.0023 \\
Weighted mean & 1.3384$\pm$0.1254 & 0.0133$\pm$0.0034 & 0.0443$\pm$0.0028 \\
Product & 2.5079$\pm$1.2417 & 0.0113$\pm$0.0012 & 0.0074$\pm$0.0004 \\
PNA (42) & 0.4483$\pm$0.0630 & 0.0115$\pm$0.0011 & 0.0321$\pm$0.0027 \\
PNA (64) & 0.3681$\pm$0.0581 & 0.0088$\pm$0.0007 & 0.0237$\pm$0.0019 \\
Signed power mean & 1.1211$\pm$0.0479 & 0.0089$\pm$0.0012 & 0.0335$\pm$0.0022 \\
Mixture & 0.9060$\pm$0.0333 & 0.0144$\pm$0.0002 & 0.0224$\pm$0.0018 \\
Validation (5 choices) & 0.1192$\pm$0.0149 & 0.0091$\pm$0.0017 & 0.0074$\pm$0.0004 \\
Validation (9 choices) & 0.1192$\pm$0.0149 & 0.0081$\pm$0.0009 & 0.0074$\pm$0.0004 \\
\bottomrule\end{tabular}
\end{table}

\begin{figure}[t]
\centering\includegraphics[width=.98\linewidth]{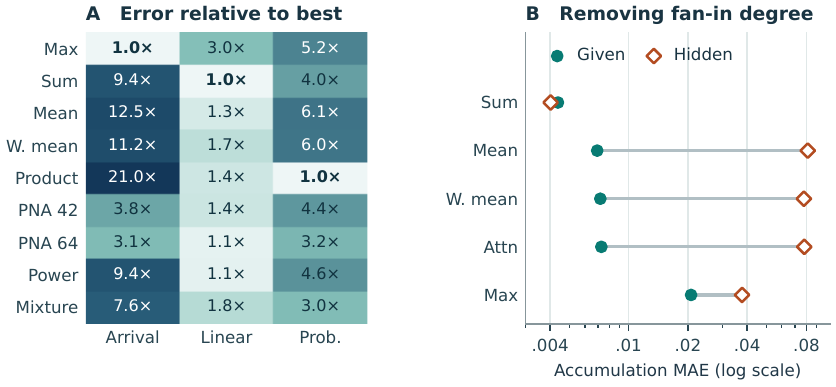}
\caption{A. Ratios of mean MAE to the lowest candidate mean in each column of Table~\ref{tab:adaptive}. B. Separate ten-seed experiment with a longer budget. Hiding fan-in degree leaves sum competitive and markedly increases error for normalized pooling.}
\label{fig:choice}
\end{figure}

\paragraph{What validation recovers.}
Max gives the lowest arrival-time MAE, sum the lowest accumulation MAE, and product the lowest probability MAE in this run (Table~\ref{tab:adaptive}). For timing, the best adaptive candidate is the wider PNA variant, with $0.3681/0.1192=3.09$ times the error of max. For probability the best adaptive candidate is the mixture, at $0.02237/0.00735=3.04$ times the error of product. The two PNA variants combine mean, standard deviation, maximum and minimum with degree scalers \citep{corso2020pna}. Appendix~\ref{sec:impl} gives the exact variants and parameter counts.

Searching all nine candidates selects max and product in eight of eight seeds for their respective tasks. It selects the signed power mean five times, sum twice and full-width PNA once for accumulation. The resulting accumulation MAE is 0.00814, compared with 0.00806 for always choosing sum. Thus the circuit rule can prioritize one fit when validation search is costly. The data give little reason to expect an accuracy advantage over a successful search. All candidates were evaluated retrospectively, so this comparison does not establish a prospective compute saving.

\paragraph{Which differences are stable?}
We report exact two-sided paired Wilcoxon tests over matched seeds as descriptive evidence. For max versus mean on arrival, sum versus max on accumulation, and product versus max on probability, all eight paired differences favor the indicated choice ($p=0.0078125$ each, Holm-adjusted $p=0.02344$ within this group of three). The targets were known during method development. The tests measure seed variation on these graphs, with no sampling model for future circuits. A separate ten-seed run gives weighted mean the lowest accumulation error (Appendix~\ref{sec:archive}). Our conclusion about accumulation concerns access to counts and weights, with a ranking that varies with the training protocol.

\section{When counts and weights matter}
\begin{table}[t]
\centering\small
\caption{Fan-in ablation on weighted accumulation. All models retain the source flag and fan-out. Ratio is hidden divided by given for the same operator. Ten seeds per cell.}
\label{tab:degree}
\begin{tabular}{lrrr}\toprule
Operator & Degree given & Degree hidden & Ratio\\\midrule
Max & 0.02076$\pm$0.00039 & 0.03766$\pm$0.00046 & 1.81$\times$ \\
Sum & 0.00438$\pm$0.00038 & 0.00402$\pm$0.00017 & 0.92$\times$ \\
Mean & 0.00693$\pm$0.00026 & 0.08118$\pm$0.00140 & 11.71$\times$ \\
Weighted mean & 0.00719$\pm$0.00044 & 0.07764$\pm$0.00120 & 10.80$\times$ \\
Attention & 0.00727$\pm$0.00054 & 0.07800$\pm$0.00154 & 10.72$\times$ \\
\bottomrule\end{tabular}
\end{table}
The degree ablation zeros the log fan-in channel while keeping input dimension and initialization protocol fixed. With counts available, mean, attention and weighted mean each reach MAE below 0.0073. Hiding counts raises their respective errors by factors of 11.71, 10.72 and 10.80 (Table~\ref{tab:degree}). The often larger comparison to sum answers a different question. For example, without degree, mean has $0.08118/0.00402\approx20.2$ times the error of sum. The small change for sum has raw $p=0.0645$. The ablation supports a dependence on explicit degree in this setting, even though other node statistics can carry indirect information about counts.

\paragraph{Weight scale in conventional architectures.}
The eight-layer GraphSAGE and GAT variants use affine messages on concatenated source states and edge features \citep{hamilton2017graphsage,velickovic2018gat}. We vary $\alpha$ while keeping the graph draws fixed. The average incoming weight passes one in the last condition. This graph average does not imply a uniform contraction at any setting. Max outperforms mean in GraphSAGE throughout, including without layerwise $\ell_2$ normalization, while GAT attention has lower mean error than its max variant at each setting (Table~\ref{tab:weight}). A simple threshold in mean incoming weight fails to explain the pattern. The edge-pairing obstruction in Section~2 suggests an experiment with an explicit edge--state product.
\begin{table}[t]
\centering\small\setlength{\tabcolsep}{4pt}
\caption{Accumulation MAE, eight seeds. $\bar w$ averages the total incoming weight over nonsources within graphs, then over training graphs. Compare columns within a row because the target scale changes.}
\label{tab:weight}
\begin{tabular}{rrrrrrrrrr}\toprule
& &\multicolumn{3}{c}{GraphSAGE}&\multicolumn{3}{c}{No normalization}&\multicolumn{2}{c}{GAT}\\
$\alpha$ & $\bar w$ & Mean & Sum & Max & Mean & Sum & Max & Attn & Max\\\midrule
0.06 & 0.208 & 0.0178 & 0.0174 & 0.0152 & 0.0170 & 0.0159 & 0.0131 & 0.0091 & 0.0140 \\
0.12 & 0.417 & 0.0437 & 0.0420 & 0.0334 & 0.0413 & 0.0403 & 0.0298 & 0.0231 & 0.0337 \\
0.22 & 0.764 & 0.1787 & 0.2744 & 0.1252 & 0.1686 & 0.1814 & 0.1056 & 0.1040 & 0.1228 \\
0.30 & 1.042 & 0.6172 & 0.6565 & 0.5062 & 0.5669 & 0.6809 & 0.3836 & 0.3849 & 0.4172 \\
\bottomrule\end{tabular}
\end{table}

\section{Signal probability and switching}\label{sec:logic}
Let primary inputs be independent Bernoulli variables with probabilities drawn once per graph from $U[0.15,0.85]$. Each internal node draws an AND, OR or XOR gate uniformly. Given \emph{independent} fan-ins with marginal probabilities $p_i$, the gate rules are
\begin{equation}
 p_{\mathrm{AND}}=\prod_i p_i,\qquad
 p_{\mathrm{OR}}=1-\prod_i(1-p_i),\qquad
 p_{\mathrm{XOR}}=\tfrac12\left(1-\prod_i(1-2p_i)\right).
\end{equation}
The XOR identity follows by factoring the expectation of $(-1)^{\sum_i X_i}$. This model is a convenient reference for the controlled comparison. Reconverging paths can share ancestors even with independent primary inputs \citep{parker1975probabilistic}. For example, $X\land X=X$, whereas the independence calculation gives $p^2$. No rule using only the two marginals can generally recover the joint distribution.

\paragraph{Simulation protocol.}
We evaluate each random DAG on 10,000 independent pairs of input vectors. Within a vector, a shared wire carries the same bit to all sinks. We estimate static probability from the first vector and toggle probability from disagreement across the pair. For independent cycles the population toggle probability is $2p(1-p)$. Thus this is a second target transformation under the same input model. It excludes glitches, temporal workload correlation and capacitance-weighted power. The maximum binomial standard error for a single probability estimate is 0.005. The graph-average absolute difference between the independent recurrence and simulated probability over internal nodes is 0.0328 on the test set.

\begin{table}[t]
\centering\small
\caption{Simulation MAE on held-out random graphs and held-out nodes of ten EPFL AIGs. Intervals cover eight seeds. The analytic rule has one prediction per synthetic node. Its AIG score varies with the node split. A dash marks an untested setting.}
\label{tab:logic}
\begin{tabular}{lrrr}\toprule
Predictor & Random, static & Random, toggle & AIG, static\\\midrule
Max & 0.0595$\pm$0.0032 & 0.0621$\pm$0.0061 & 0.0439$\pm$0.0023 \\
Sum & 0.0531$\pm$0.0017 & 0.0723$\pm$0.0068 & 0.0453$\pm$0.0026 \\
Mean & 0.0676$\pm$0.0025 & 0.0985$\pm$0.0051 & 0.0535$\pm$0.0067 \\
Attention & 0.0683$\pm$0.0016 & 0.0928$\pm$0.0098 & 0.0601$\pm$0.0063 \\
Product & 0.0369$\pm$0.0003 & 0.0488$\pm$0.0031 & 0.0469$\pm$0.0041 \\
Weighted mean & 0.0672$\pm$0.0023 & 0.0966$\pm$0.0075 & --- \\
Independence rule & 0.0309 & 0.0285 & 0.0476$\pm$0.0013 \\
\bottomrule\end{tabular}
\end{table}

Product leads the learned reducers on both synthetic targets in Table~\ref{tab:logic}. Yet simply propagating the independence rules and predicting $2q(1-q)$ for toggling from the resulting probability $q$ beats every trained model on both targets. All rows pool the same 7,809 nodes, including primary inputs. The analytic rule has access to the gate equations that the models must learn.

Following work on And-Inverter Graph (AIG) learning \citep{li2022deepgate}, we simulate 10,000 patterns per EPFL design and use $1-q$ on complemented edges in the analytic rule. Max has the lowest sample mean. The max--product comparison is inconclusive (raw $p=0.195$). Gate types, inversion, topology, split and training budget vary across the two settings. The ranking change cannot isolate an effect of reconvergence.

\section{Timing on mapped and sequential circuits}\label{sec:engine}
We use the EPFL combinational suite \citep{amaru2015epfl} and mapped standard-cell netlists. The proxy constructs scalar delays from a Liberty rise table and a fan-out load approximation. A longest-path calculation gives exact answers under this model. OpenSTA instead propagates timing using the mapped cells and their library data. We match reported arrivals to nets by name and mask unreported values. Agreement with a reimplementation of our scalar recurrence checks only the proxy computation. OpenSTA can differ from this proxy at any internal node.

\paragraph{Which timing information is available?}
Our primary timing DAG comparison (Section~\ref{sec:dag}) divides each design's targets by its largest labeled \emph{training} arrival. We also report relative-position experiments in which the divisor uses all labeled nodes, including validation and test nodes. This second convention can affect both fitting and model selection. We identify it as full-design scaling. Appendix~\ref{sec:scales} quantifies the difference. Section~\ref{sec:scalar} separately studies designs with no training labels.

\paragraph{Within-design prediction.}
The archived GraphSAGE and GAT runs use width 64, eight untied layers and edge features for all variants. GraphSAGE concatenates the node state and pooled messages. GAT uses four attention heads and a residual connection. Its max variant bypasses the attention scores, leaving those parameters inactive. We pool the graphs, permute nodes with seed $1000+s$ and partition them 60/15/25 for training, validation and test. The graph and its features remain visible. Scoring intersects each partition with the label mask. The mapped proxy covers 13 designs and 47,425 nodes. The archived engine comparison covers 12 of these designs, with 44,585 scored nodes out of 47,117. The additional design in the proxy cohort is \op{dec}.

\begin{table}[t]
\centering\small
\caption{Archived timing experiments. Node-pooled MAE with full-design scaling, ten seeds. Percentages are reductions in mean MAE relative to the first operator in each block. OpenSTA supplies the three corner rows and both sequential rows.}
\label{tab:timing}
\begin{tabular}{lrrrrrr}\toprule
&\multicolumn{3}{c}{GraphSAGE}&\multicolumn{3}{c}{GAT}\\
Setting & Mean & Max & Reduction & Attention & Max & Reduction\\\midrule
Mapped proxy & 0.0299 & 0.0221 & 26.0\% & 0.0308 & 0.0270 & 12.3\% \\
Typical & 0.0381 & 0.0316 & 17.0\% & 0.0368 & 0.0332 & 9.7\% \\
Fast & 0.0377 & 0.0320 & 15.0\% & 0.0374 & 0.0341 & 8.8\% \\
Slow & 0.0368 & 0.0303 & 17.7\% & 0.0364 & 0.0331 & 9.1\% \\
Feedback & 0.0364 & 0.0224 & 38.4\% & 0.0225 & 0.0155 & 31.3\% \\
Pipeline & 0.0286 & 0.0212 & 25.8\% & 0.0210 & 0.0147 & 30.2\% \\
\bottomrule\end{tabular}
\end{table}

At the typical corner the GraphSAGE mean-to-max change reduces average error from 0.0381 to 0.0316. GAT decreases from 0.0368 to 0.0332 (Table~\ref{tab:timing}). Both changes favor max on all ten seeds, giving $p=0.00195$ each. We use the original design-specific maximum arrival to normalize both labels and proxy edge features in this archived evaluation. This requires the full target scale even to construct the inputs. Separately, with proxy-scaled inputs and full-design target scales on 15 designs, max lowers average error in all three model families across four library and mapping settings (Appendix~\ref{sec:libraries}).

\paragraph{Sequential circuits.}
The feedback set contains an accumulator, counter, LFSR, control FSM, IIR filter and MAC accumulator. The pipeline set contains a pipelined multiplier and adder. For these experiments we retain register data arcs in the message graph and distinguish register outputs by a flag. A register starts a new timing path. The full graph may contain cycles even though the combinational timing dependencies between registers are acyclic. With OpenSTA labels the max variants reduce error in both groups. A separate extension to seven feedback and four pipeline designs preserves both improvements on every seed (Appendix~\ref{sec:seq11}). The evidence is weaker for max versus sum on pipelines.

\paragraph{Before and after mapping.}
On 13 common designs, max and attention are nearly tied on AIGs (0.0627 and 0.0625). On mapped netlists max beats four alternatives on every seed (Table~\ref{tab:matched}). The estimated gap to sum shrinks and the gap to mean grows. Both change intervals include zero. Mapping also changes nodes and delays.

\subsection{A timing-specific DAG model}\label{sec:dag}
Sinks affect a gate's load while drivers supply candidate arrivals. Inspired by the separation of net and cell computation in \citet{guo2022timing}, we fix reverse aggregation and vary forward aggregation on net nodes.

For an initial embedding $h^0$ and proxy delay $q$, the reverse stage computes
\[
 a_v=h_v^0+U_{\rm load}\left(h_v^0,\sum_{vw\in E} M_{\rm load}(h_w^0,q_{vw})\right).
\]
The sum is fixed in this stage. With $h_v=a_v$ at sources, the forward stage visits other nodes in topological order and computes
\[
 h_v=a_v+U_{\rm cell}\left(a_v,A_{uv\in P(v)}M_{\rm cell}(h_u,a_v,q_{uv})\right).
\]
We vary $A$ and its parameters. \citet{guo2022timing} use parallel sum and max channels. To test this idea at fixed width, we also sum the first 32 message coordinates, take the maximum over the other 32 and concatenate the results (Dual). Attention uses an affine score on $[h_u,a_v]$, leaky ReLU and a destination-wise softmax. Width-64 SiLU MLPs give 54,465 parameters, or 54,594 with attention. This net-level adaptation omits pin-level slew, learned library queries and auxiliary losses. We do not evaluate routed slack.

\begin{table}[!ht]
\centering\small\setlength{\tabcolsep}{3pt}
\caption{Timing DAG, 13 designs, training-only scales. MAE and paired gaps from max include 95\% Student intervals across ten seeds. Wins count seeds favoring max.}
\label{tab:trainscale}
\begin{tabular}{lrrrrrr}\toprule
 &\multicolumn{3}{c}{Pooled test nodes}&\multicolumn{3}{c}{Equal design weights}\\
Forward & MAE & Gap & Wins & MAE & Gap & Wins\\\midrule
Max & 0.0378$\pm$0.0019 & --- & --- & 0.0809$\pm$0.0064 & --- & --- \\
Mean & 0.0647$\pm$0.0039 & +0.0270$\pm$0.0043 & 10 & 0.1011$\pm$0.0059 & +0.0203$\pm$0.0073 & 10 \\
Sum & 0.0490$\pm$0.0013 & +0.0113$\pm$0.0013 & 10 & 0.0850$\pm$0.0053 & +0.0042$\pm$0.0045 & 7 \\
Attention & 0.0532$\pm$0.0042 & +0.0155$\pm$0.0054 & 9 & 0.1017$\pm$0.0092 & +0.0209$\pm$0.0136 & 9 \\
Dual & 0.0378$\pm$0.0014 & +0.0001$\pm$0.0020 & 5 & 0.0733$\pm$0.0044 & -0.0075$\pm$0.0072 & 3 \\

\bottomrule\end{tabular}
\end{table}

\paragraph{Training-only normalization.}
The updated parser handles constants and wire aliases. Including \op{dec} gives 44,885 scored nodes out of 47,467. After splitting nodes, we divide each design's targets by its maximum training arrival. Held-out values can exceed one. Edges use the largest proxy arrival, computed without engine labels. We refit four reducers and added the two-channel control after inspecting the full-design results (Appendix~\ref{sec:scales}).

\paragraph{Sensitivity to the evaluation protocol.}
Max lowers MAE relative to mean by 41.7\% when pooling nodes and by 20.0\% when weighting designs equally (Table~\ref{tab:trainscale}). Against sum these reductions are 23.0\% and 4.9\%. Dual and max split the pooled comparison five seeds each. With equal design weights Dual has the lowest mean MAE, 0.0733 versus 0.0809 for max. Three designs supply nearly 70\% of the test nodes (Appendix~\ref{sec:designdetail}).

\paragraph{Global context.}
In a Transformer with global attention, level features and full-design scales, local max lowers MAE from 0.0254 to 0.0221 versus local mean at equal capacity (Appendix~\ref{sec:gt}).

\section{Transfer without a test-design timing scale}\label{sec:scalar}
\paragraph{Scalar controls.}
To compare schedules without changing the learned capacity, let $z=0$ on sources and propagate
\[
 z_v=A_{uv\in P(v)}(z_u+q_{uv}),\qquad
 \hat y_v=\hat c z_v,\qquad
 \hat c=\frac{\sum_{v\in\mathcal T}z_v y_v}{\sum_{v\in\mathcal T}z_v^2}.
\]
We fit one slope per reducer and schedule using labeled training nodes $\mathcal T$. Both eight synchronous rounds starting at zero and a full sweep use the same messages. For unseen design $g$ we score $\nmae_g=\MAE_g/\max_{v\in g}y_v$ over available labels. The denominator enters evaluation only. We average designs equally.

\paragraph{Unseen AIGs and depth extrapolation.}
With $q_{uv}=1$, full max gives the longest unweighted path length. Targets use load- and inversion-dependent delays in fixed units. Of the 16 AIGs at depths 3--287 we keep \op{dec} and \op{max} as training endpoints, holding out each other design in turn (15 training designs). We then fit on all 16 and test \op{log2}, \op{div} and \op{sqrt} at depths 444, 4,372 and 5,058. Depth and design identity vary together.

\begin{table}[t]
\centering\small
\caption{Scalar controls on unseen designs. Macro-average nMAE. The AIG tests predict proxy arrival from topology. The lower four rows predict OpenSTA labels from cell-delay proxies on the same 15 design identities, with each design held out in turn.}
\label{tab:scalar}
\begin{tabular}{lrrrrr}\toprule
& &\multicolumn{2}{c}{Eight rounds}&\multicolumn{2}{c}{Full sweep}\\
Test set & Designs & Max & Mean & Max & Mean\\\midrule
AIG within range & 14 & 0.7636 & 0.5399 & 0.1984 & 0.3636 \\
AIG log2 & 1 & 0.2532 & 0.2436 & 0.0913 & 0.2205 \\
AIG div & 1 & 0.4817 & 0.4817 & 0.0594 & 0.4812 \\
AIG sqrt & 1 & 0.5095 & 0.5067 & 0.0276 & 0.4984 \\
Nangate45 & 15 & 0.1920 & 0.4243 & 0.0687 & 0.3728 \\
Nangate45, $-D$ 50 & 15 & 0.2932 & 0.4725 & 0.0920 & 0.4317 \\
Sky130 & 15 & 0.2064 & 0.3147 & 0.1252 & 0.3032 \\
ASAP7 & 15 & 0.2710 & 0.3723 & 0.1072 & 0.3631 \\
\bottomrule\end{tabular}
\end{table}

Full max improves on full mean for 11 of 14 interior designs, averaging 0.1984 versus 0.3636 (Table~\ref{tab:scalar}). It struggles on \op{bar} (0.794). Eight rounds of max saturate at eight on deep paths, so the shared slope can overpredict shallow designs. Each deeper design has lower full-max error than the interior average.

\paragraph{Held-out OpenSTA labels across libraries.}
We set $q_{uv}$ to a mapped cell delay proxy before design normalization. For each of 15 designs (excluding \op{mem\_ctrl}) we calibrate on the other 14. We refit separately for two Nangate45 mappings (one with ABC delay target 50), Sky130 high-density and ASAP7 predictive libraries \citep{clark2016asap7}. This tests new designs within a library.

\begin{figure}[t]
\centering\includegraphics[width=\linewidth]{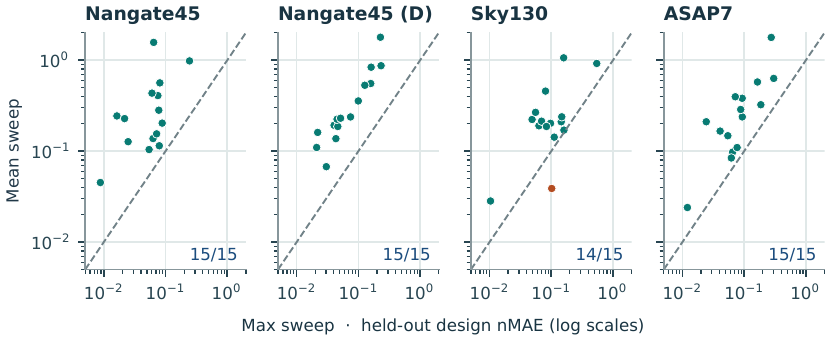}
\caption{Full scalar sweeps against OpenSTA. Each point represents one held-out circuit. Above the diagonal, max has lower error. Counts indicate max wins. D denotes the alternate mapping. Designs recur across panels.}
\label{fig:pdk}
\end{figure}

Full max beats full mean in 59 of 60 cases (Figure~\ref{fig:pdk}). Sky130 \op{voter} favors mean, 0.0389 versus 0.1017. Cases share designs and training sets. The control directly computes a longest path with approximate delays. The experiment does not measure how reliably a neural network can learn that computation.

\section{What the neural extrapolation experiment measures}\label{sec:archivedtransfer}
\begin{table}[t]
\centering\small
\caption{Archived AIG transfer with oracle scales. Median nMAE over ten seeds. We average the deep pair per seed before taking the median.}
\label{tab:transfer}
\begin{tabular}{lrrrrrr}\toprule
&\multicolumn{3}{c}{\op{log2}}&\multicolumn{3}{c}{\op{div} and \op{sqrt}}\\
Features & Max & Mean & MLP & Max & Mean & MLP\\\midrule
none & 0.2375 & 0.2090 & 0.2214 & 0.2680 & 0.2882 & 0.2732 \\
rwse & 0.1930 & 0.1849 & 0.2358 & 0.3144 & 0.2999 & 0.2715 \\
level & 0.0257 & 0.0201 & 0.0400 & 0.1292 & 0.1041 & 0.0739 \\
\bottomrule\end{tabular}
\end{table}
The archived study trains on 14 AIGs, validates on \op{int2float} and \op{ctrl}, and tests the three deeper designs. Both GNNs use full topological sweeps. Dividing targets and edge delays by each design's true critical delay gives an oracle scale and shrinks input delays on deep designs.

Level encoding adds relative level, log level, relative remaining depth and log depth. Random-walk encoding (rwse) estimates return probabilities. Level features improve mean pooling on \op{log2} from 0.2090 to 0.0201. An MLP with these features has the lowest median on the deep pair (Table~\ref{tab:transfer}). Predicting relative position by $\ell(v)/\ell_{\max}$ alone gives errors 0.0436, 0.00346 and 0.0378 on \op{log2}, \op{div} and \op{sqrt}. Converting these estimates to absolute time still requires a scale.

\paragraph{Separating design transfer from depth extrapolation.}
With fixed delays and level features on 14 unseen interior designs, max has lower median error than mean (0.1113 versus 0.1547) but higher average (0.2219 versus 0.1948). Without levels a max sweep reaches 9,025 times the critical delay on \op{square} (Appendix~\ref{sec:withinrange}).

With levels on \op{div}, eight-round mean gives 0.0463 with oracle scaling versus 0.4267 in fixed units (Appendix~\ref{sec:neuraldeep}). Input scaling, targets and fitted parameters all change.

\paragraph{What can one fitted slope explain?}
A direct comparison with Table~\ref{tab:scalar} would mix training sets. Instead, for each neural split we fit $\hat y_v=\hat c\,\ell(v)$ on exactly its training designs, excluding validation and test circuits. All models in Table~\ref{tab:levels} have access to level. Computing it requires a full traversal even for eight-round predictors.

\begin{table}[!ht]
\centering\small
\caption{Post-hoc comparison on matched AIG splits. All predictors use fixed units. The scalar fits a slope on level. All neural models have level features. Interior rows summarize 14 designs.}
\label{tab:levels}
\begin{tabular}{lrrrrrr}\toprule
 & & \multicolumn{2}{c}{Sweep} & \multicolumn{2}{c}{Eight rounds} & \\
Test & Scalar & Max & Mean & Max & Mean & MLP\\\midrule
Interior mean & 0.1807 & 0.2219 & 0.1948 & 0.2151 & 0.2758 & 0.9514 \\
Interior median & 0.1462 & 0.1113 & 0.1547 & 0.1864 & 0.1727 & 0.5091 \\
log2 & 0.0913 & 0.0932 & 0.1473 & 0.1187 & 0.0943 & 0.1405 \\
div & 0.0594 & 0.4216 & 0.4201 & 0.4345 & 0.4267 & 0.4495 \\
sqrt & 0.0276 & 0.4568 & 1.5303 & 0.4685 & 0.4622 & 0.4825 \\
\bottomrule\end{tabular}
\end{table}

The scalar predictor has the lowest within-range average, 0.1807, but beats the max sweep on just six of 14 designs. The max sweep has the lower median. On the three deeper circuits the scalar has lower error than every learned predictor shown, with particularly large differences on \op{div} and \op{sqrt}. A path length calibrated on other circuits can therefore be a strong reference for these proxy labels. It would be premature to extend this ranking to unseen OpenSTA designs.

\clearpage
\begin{figure}[!ht]
\centering\includegraphics[width=.98\linewidth]{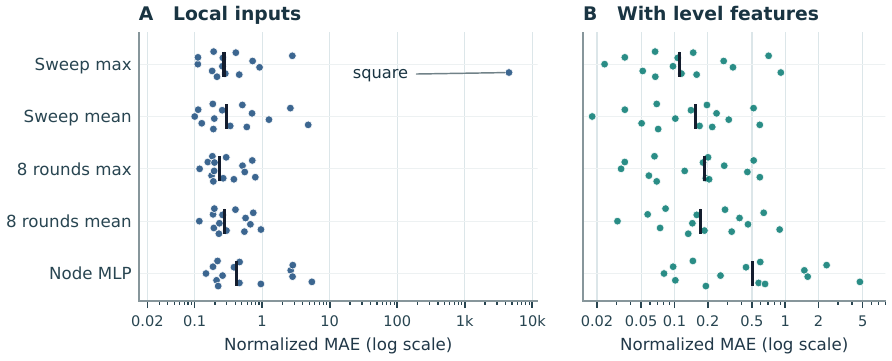}
\caption{Neural transfer in fixed units. Each point is one of the 14 held-out designs, averaged over its two seeds. Bars give the median across designs. Vertical offsets separate overlapping points. The left axis extends to 10,000 to retain the extreme error on \op{square}. The right panel uses a narrower range.}
\label{fig:unseen}
\end{figure}

\section{Discussion and limitations}
Figure~\ref{fig:unseen} shows why the choice of summary matters. With local inputs, most designs fall far below the mean error of the max sweep. The model can look competitive on a typical design yet fail badly on a particular circuit. Adding level features reduces the largest observed error for that sweep, although the test set is too small to estimate the frequency of such failures.

The most defensible recommendation is to specify the local target, identify sufficient input statistics and test a short list of reducers with paired validation. For arrival time, include max and a directly calibrated propagation rule. For additive quantities, retain degree and the edge--state association. For signal probabilities, compare a stabilized product with alternatives on simulated logic. A product layer cannot recover an arbitrary joint distribution from marginal probabilities.

The intervals describe training and, where applicable, node partition randomness. The EPFL circuits are a small public benchmark. Repeating seeds cannot establish coverage of industrial netlists. Our engine tests omit detailed routing parasitics and signoff variation. They concern arrival prediction, with no evidence of runtime savings over a timer. The sequential designs span a few functions, and the synthetic tasks were chosen to give interpretable reference computations. The adaptive comparison covers particular implementations and one training regime. In particular, an adaptive layer that contains a maximum still has to learn when and how to use it. With full-design scaling on the refreshed OpenSTA cohort, validation chooses max on seven of ten seeds in the timing model and PNA on the other three, with nearly identical error to fixed max (Appendix~\ref{sec:enginechoices}).

\paragraph{Reproducibility.}
We retain run scores and analysis scripts. The extension comprises 1,112 fits, 13 execution checks and 50 additional training-scale runs. Separate controlled and simulation studies contribute 708 fits. We used local CPU and Apple MPS workers, accumulating gradients over disjoint graph partitions when needed. OpenAI Codex assisted with code, experiment execution, statistical analysis, figures and writing.

\paragraph{Conclusion.}
For within-design timing, compare max, parallel sum and max channels, and a calibrated propagation rule. For weighted accumulation, preserve counts and the pairing of edge weights with source states. For probabilities, check the independence assumption on simulated logic. In all three cases, a useful local rule still needs a model that can deliver, update and preserve the required information.

\clearpage
\appendix
\section{Implementation and statistical details}\label{sec:impl}
\paragraph{Fixed and adaptive reductions.}
The weighted mean uses a positive softplus transform of an affine edge score, normalized by the incoming sum of scores. The controlled attention scorer is affine on the source and receiving states before softmax. The product reducer computes the parity of negative entries and exponentiates the sum of log magnitudes. Magnitudes are floored at $10^{-6}$ and the log sum is clipped to $[-6,6]$. This stabilizes training and precludes exact multiplication in parts of the domain.

PNA concatenates mean, standard deviation, minimum and maximum under identity, logarithmic amplification and attenuation. We use $\log(1+k)/1.2$ for amplification and $1.2/\max(0.2,\log(1+k))$ for attenuation. A learned linear map projects the concatenation back to the hidden width. The mixture uses shared softmax logits over max, sum, mean and product. For each channel the signed power mean approximately implements
\[
 k^{\sigma(\gamma)}\tanh(2\bar m)\left(k^{-1}\sum_i |m_i|^p\right)^{1/p},
\]
with $p$ given by softplus plus 0.5, capped at 12. Magnitudes are clipped to $[10^{-4},50]$ and the power mean uses a stabilized log-domain calculation. This is a custom learnable pooling control, distinct from the rational LAF family of \citet{pellegrini2021laf}. The timing probe has 33,665 parameters for max, 35,911 for width-42 PNA and 82,881 for width-64 PNA. The last configuration explicitly increases capacity.

\paragraph{Optimization.}
The extended experiments use Adam with initial rate $0.003$, cosine decay, gradient norm clipping at one, and training-only mean and standard deviation for the regression loss. Synthetic graphs use seeds $10000+i$, $20000+i$ and $30000+i$ for train, validation and test. Probability sampling adds 500,000 to each graph seed. We check validation MSE every five epochs for the controlled, degree and random simulation probes. Epoch caps and patience are 450/90, 800/120 and 400/80 respectively. The weight sweep uses a separate 48/16/16 graph split with cap 400 and patience 90. The real AIG simulation uses 300 epochs at most, with 60/15/25 node splitting and a polarity bit on each edge. All simulation scores include primary inputs. Fixed label draws are shared across optimization seeds. Reported intervals use the seed sample standard deviation times $t_{0.975,n-1}/\sqrt{n}$. Exploratory paired tests outside the stated Holm family are unadjusted.

\paragraph{Design inventory.}
The archived mapped proxy cohort comprises adder, arbiter, bar, cavlc, ctrl, dec, int2float, max, multiplier, priority, sin, square and voter. The 15-design comparison adds i2c and router. The simulation set comprises adder, bar, cavlc, ctrl, dec, i2c, int2float, max, priority and router. AIG timing uses a NAND2 delay depending on source fan-out and an inverter increment for a complemented input. For the scalar controls the reference unit is the NAND2 proxy driving two inverter input capacitances. The mapped proxy takes the absolute first entry of a cell rise row and adds its nonnegative endpoint slope times fan-out (at least one) and the mean library capacitance proxy. Explicit wire aliases have zero proxy delay. We use matched output nets, with 48,226, 38,641 and 51,057 scored nodes in the alternate Nangate45, Sky130 and ASAP7 settings respectively.

\clearpage
\section{Archived experiments and comparability}\label{sec:archive}
\begin{table}[!ht]
\centering\small
\caption{Earlier controlled probe. Raw MAE with 95\% Student intervals over ten seeds. The lowest linear mean here belongs to weighted mean. Training protocols differ from Table~\ref{tab:adaptive}.}
\begin{tabular}{lrrr}\toprule
Operator & Arrival & Accumulation & Probability\\\midrule
max & 0.10689$\pm$0.05567 & 0.02065$\pm$0.00271 & 0.02656$\pm$0.00189 \\
sum & 1.07623$\pm$0.08754 & 0.00813$\pm$0.00156 & 0.00670$\pm$0.00033 \\
mean & 1.09558$\pm$0.02746 & 0.00920$\pm$0.00370 & 0.01040$\pm$0.00291 \\
wmean & 0.95262$\pm$0.05299 & 0.00734$\pm$0.00361 & 0.01011$\pm$0.00287 \\
attn & 0.88173$\pm$0.12406 & 0.00814$\pm$0.00328 & 0.00806$\pm$0.00023 \\
lse & 0.77319$\pm$0.24728 & 0.01364$\pm$0.00711 & 0.00590$\pm$0.00037 \\
prod & 1.58176$\pm$0.31734 & 0.01437$\pm$0.00889 & 0.00234$\pm$0.00101 \\
\bottomrule\end{tabular}
\end{table}
\begin{table}[!ht]
\centering\small
\caption{Earlier within-design probe, ten seeds. Each block gives mean normalized MAE, its difference from the max row and its ratio to the max row. LSE is a learned-temperature log-sum-exp.}
\begin{tabular}{lrrrrrr}\toprule
&\multicolumn{3}{c}{16 AIGs}&\multicolumn{3}{c}{13 mapped designs}\\
Operator & MAE & Difference & Ratio & MAE & Difference & Ratio\\\midrule
Max & 0.0115 & 0.0000 & 1.00 & 0.0053 & 0.0000 & 1.00 \\
Mean & 0.0920 & 0.0805 & 8.03 & 0.0363 & 0.0310 & 6.88 \\
Sum & 0.1051 & 0.0937 & 9.18 & 0.0310 & 0.0257 & 5.88 \\
Attention & 0.1143 & 0.1029 & 9.98 & 0.0464 & 0.0411 & 8.80 \\
LSE & 0.0450 & 0.0335 & 3.92 & 0.0243 & 0.0191 & 4.62 \\
\bottomrule\end{tabular}
\end{table}

The two archived representations contain 138,591 and 47,425 nodes respectively. The older mapped loader excluded three designs with many BLIF truth-table blocks. The extended parser handles constants and simple wire aliases explicitly. It rejects multi-input truth tables that would require a separate logic mapping. This changes the node inventory. We keep the archived comparisons separate from the new scalar results. Neither test-node splits nor input scales make an archived within-design score directly comparable to the held-out design scores.

\paragraph{Fan-in sweep.}
One possible explanation for the timing result is that sum should lose progressively more information about the maximum as fan-in increases. Holding graph generation and width fixed except for the fan-in cap, we obtain sum-to-max MAE ratios of 6.97, 4.43, 6.46, 25.57, 9.71 and 4.43 at caps of 2, 3, 4, 6, 8 and 12. The Spearman coefficient across these six settings is 0.143. We count each distinct (cap, reducer, seed) once after checking identical test errors for repeated records in these two arms. Eight seeds contribute per arm and cap. A large advantage at one cap alone gives little information about monotonicity.

\paragraph{Two other tasks.}
On a synthetic congestion task the target sums $(w+h)/(wh)$ over nets whose bounding boxes cover a grid cell, with $w,h$ the box dimensions in cells. Holding sum pooling fixed, explicit net nodes and net-to-grid coverage edges give MAE 0.1184, compared with 0.9354 for clique expansion, 0.9363 for degree-normalized cliques and 1.2200 for a grid alone (eight seeds). The coverage edges supply extra geometric information, so this comparison changes the inputs as well as the graph. On a resistive mesh with a direct linear solve as the reference, six reductions in a 16-round bidirectional model span MAEs 0.5920--0.7764 over five seeds. Such a small seed count permits only a coarse comparison. We draw no general conclusion about operator choice for iterative linear solves.
\clearpage
\section{Mapping on a common set of designs}\label{sec:matched}
A change of representation can change the ordering of two aggregators. To examine this possibility we hold the design names fixed at the 13 in Appendix~\ref{sec:impl}. The AIGs contain 88,742 nodes and the mapped circuits contain 47,467. Every internal AIG gate has two inputs. In the mapped netlists the library, synthesis and treatment of aliases affect which edges and nodes remain. Each representation uses its corresponding scalar delay model. Both the target and the edge delays are divided by the maximum proxy arrival of that design. These scores therefore measure relative timing within a design.

We fit the same width-64 topological probe with five reductions, ten seeds and a 350-epoch cap on each representation. For each seed we repeat the 60/15/25 split on the corresponding node inventory, with identical splits across reductions. We check validation MSE every ten epochs and at the end, retaining the best checkpoint. We stop after more than 80 epochs without improvement at a check, or if the training loss becomes nonfinite. We retain all seeds in the comparison. Graph partitions contribute to the same gradient before each update.

\begin{table}[!ht]
\centering\small
\caption{Common designs, separate node inventories. Gaps subtract max MAE. Ratios divide mean MAE by mean max MAE. The last column reports mapped gap minus AIG gap, with a 95\% Student interval over ten paired seeds. The intervals describe seed variability and have no multiplicity adjustment.}
\label{tab:matched}
\setlength{\tabcolsep}{4pt}
\begin{tabular}{lrrrrrrr}\toprule
&\multicolumn{3}{c}{13 AIGs}&\multicolumn{3}{c}{13 mapped designs}&\\
Operator & MAE & Gap & Ratio & MAE & Gap & Ratio & Change in gap\\\midrule
Max & 0.0627 & --- & 1.00 & 0.0327 & --- & 1.00 & --- \\
Mean & 0.0894 & +0.0267 & 1.43 & 0.0667 & +0.0340 & 2.04 & $+0.0073\pm 0.0362$ \\
Sum & 0.1065 & +0.0437 & 1.70 & 0.0535 & +0.0208 & 1.64 & $-0.0229\pm 0.0388$ \\
Attention & 0.0625 & -0.0003 & 1.00 & 0.0773 & +0.0446 & 2.36 & $+0.0448\pm 0.0354$ \\
LSE & 0.0803 & +0.0176 & 1.28 & 0.0485 & +0.0158 & 1.48 & $-0.0018\pm 0.0072$ \\
\bottomrule\end{tabular}
\end{table}

\paragraph{What changes with representation?}
On AIGs, the mean difference between attention and max is only $-0.00026$. Leaving out a single seed yields the lowest mean for max in six of the ten subsets and for attention in four. On mapped circuits, max beats each alternative on all ten seeds. Attention has a median mapped MAE of 0.0493 and three runs above 0.14, so its mean of 0.0773 is sensitive to large errors. Even its best mapped run has higher MAE than the worst mapped max run.

The sample mean gap for sum falls from 0.0437 to 0.0208, while the mean gap grows from 0.0267 to 0.0340. For LSE the absolute gap shrinks slightly and the ratio grows. Thus neither the absolute nor the relative measure shows uniform widening. A seed pairs the initialization and permutation rule across representations. It cannot pair nodes that synthesis merges, replaces or removes. In addition, the edge delay models differ. The change intervals for sum, mean and LSE all include zero. The changes in Table~\ref{tab:matched} cannot be attributed to fan-in alone.

\paragraph{Execution sensitivity.}
We repeated all 13 fits run before standardizing the CPU implementation to one thread with gradient accumulation over disjoint graphs. These were the ten AIG max runs, the first two AIG LSE runs and the first AIG sum run. We used all repeats in place of their respective earlier runs without selecting by error. The earlier AIG means were 0.0674 for max, 0.0795 for LSE and 0.1065 for sum. This variation makes a small average advantage on AIGs especially difficult to interpret. The archived probes in Appendix~\ref{sec:archive} also used a different stopping protocol and design inventory. Comparing their absolute errors to this table would mix several changes.
\clearpage
\section{A graph Transformer with and without local messages}\label{sec:gt}
Adding design-wide attention tests whether the choice of local reduction still matters when every node can access distant states. We combine a global branch and a directed local branch, following the modular construction of \citet{rampasek2022gps}. Each of four width-64 blocks uses four heads of linear attention \citep{katharopoulos2020transformers}. For queries and keys let $\phi(x)=1+\mathrm{ELU}(x)$. A head at node $i$ on design $G$ returns
\[
 \frac{\phi(q_i)^\top \sum_{j\in G} \phi(k_j)v_j^\top}
 {\max(10^{-6},\phi(q_i)^\top \sum_{j\in G}\phi(k_j))}.
\]
Nodes in different designs never attend to each other. At level $\ell$ in a design of depth $D$ we append $\ell/D$, $\log(1+\ell)/10$ and $1-\ell/D$ to the node features. The local branch pools affine functions of predecessor states and proxy edge delays, then combines the result with the receiving state. We add both branches to the residual state, apply layer normalization, and follow with a residual feedforward layer and another layer normalization.

\begin{table}[!ht]
\centering\small
\caption{Graph Transformer on 13 designs with full-design OpenSTA target scales. We compare local reductions with global attention present throughout. Half-width and paired gaps use 95\% Student intervals across ten seeds. A win means lower MAE with local max.}
\label{tab:gt}
\begin{tabular}{lrrrrr}\toprule
Local branch & Parameters & MAE & Half-width & Gap from max & Wins\\\midrule
Max & 154,817 & 0.0221 & 0.0011 & --- & --- \\
Mean & 154,817 & 0.0254 & 0.0005 & $+0.0033\pm 0.0009$ & 10 \\
Attention & 155,333 & 0.0239 & 0.0009 & $+0.0018\pm 0.0015$ & 8 \\
Global only & 104,897 & 0.0285 & 0.0004 & $+0.0064\pm 0.0010$ & 10 \\
\bottomrule\end{tabular}
\end{table}

The global-only variant removes the local branch, including its proxy edge features and parameters. It retains level features. Its comparison with the hybrid models thus changes information access and capacity together. We use the same label mask, splits, scaling and 260-epoch training protocol as the timing-specific DAG model. We fit all four variants on Apple MPS in single precision.

\paragraph{Local choice under global attention.}
With identical parameter counts, local max lowers mean MAE by 13.0\% relative to local mean and wins on every seed (Table~\ref{tab:gt}). The estimated reduction relative to local attention is smaller at 7.5\%, with two seeds favoring attention. This comparison suggests that supplying design-wide context leaves a measurable role for how an individual gate combines predecessor messages.

The global-only model reaches MAE 0.0285 using node attributes and position. This result reinforces the need to compare models with the same positional inputs. Comparing its error to the timing-specific DAG model would also vary depth features, capacity, schedule and the treatment of edge delays. The experiment does not establish that a Transformer can reconstruct a timing recurrence, or that these relative errors will persist on unseen designs.
\clearpage
\section{Extended sequential circuits}\label{sec:seq11}
We add a greatest-common-divisor circuit from the OpenSTA examples to the six feedback designs and add a four-tap FIR filter and an ALU to the two pipelines. All eleven designs are mapped to Nangate45. In the full message graph the seven feedback designs contain cycles, while the four pipelines are acyclic. Each group is trained and scored separately. Pooling errors across the group's test nodes gives more weight to larger designs.

\paragraph{Two different targets.}
The message graph contains register data arcs and excludes clock arcs. A feature marks the nets driven by registers. For the scalar proxy, we remove the register data arcs when computing arrival times and restart at zero at launch nodes. We model one-input BLIF aliases as buffers in this loader. This convention differs from the zero-delay wire aliases in the combinational loader. The proxy scores all 4,008 feedback nodes and 6,127 pipeline nodes.

For OpenSTA, the score mask covers 3,183 of 4,008 feedback nodes and 5,568 of 6,127 pipeline nodes. In particular, the GCD graph contains many wire aliases. Only 276 of 962 nodes have a matched engine value. Other nodes remain visible for message passing but contribute no target to training, validation or testing. Differences in coverage make a direct subtraction of the two targets' errors difficult to interpret.

\begin{table}[!ht]
\centering\small
\caption{MAE with full-design scales on 11 sequential designs, averaged over ten seeds. Engine denotes OpenSTA. The final columns count seeds in which max improves on GraphSAGE mean (S) or GAT attention (G).}
\label{tab:seq11}
\begin{tabular}{lrrrrrrr}\toprule
 & \multicolumn{3}{c}{GraphSAGE} & \multicolumn{2}{c}{GAT} & \multicolumn{2}{c}{Wins}\\
Target and group & Mean & Max & Sum & Attn. & Max & S & G\\\midrule
Engine feedback & 0.0385 & 0.0233 & 0.0353 & 0.0268 & 0.0179 & 10 & 10 \\
Engine pipeline & 0.0451 & 0.0251 & 0.0283 & 0.0245 & 0.0192 & 10 & 10 \\
Proxy feedback & 0.0321 & 0.0153 & 0.0282 & 0.0240 & 0.0155 & 10 & 10 \\
Proxy pipeline & 0.0280 & 0.0231 & 0.0276 & 0.0249 & 0.0192 & 10 & 10 \\
\bottomrule\end{tabular}
\end{table}

\paragraph{Protocol.}
The eight-layer networks use width 64. GraphSAGE normalizes each node state to unit length after the ReLU update when the norm exceeds $10^{-6}$. The GAT baseline uses four heads, while its max variant bypasses the attention scores. We divide edge features by the design's maximum proxy arrival and labels by the maximum of the selected target over scored nodes. Each seed generates a 60/15/25 node split before masking. We train for up to 500 epochs, checking validation every ten epochs and at the final epoch, with patience 120. The proxy and engine variants are fitted separately on CPU.

\paragraph{Results.}
For engine targets, replacing mean with max in GraphSAGE reduces average MAE by 39.5\% on feedback designs and 44.3\% on pipelines. Replacing attention with max in GAT reduces it by 33.2\% and 21.5\%, respectively. All four changes lower error on all ten seeds. The result is weaker against GraphSAGE sum on pipelines. The mean paired difference (sum minus max) is $0.0032\pm0.0046$ over ten seeds (95\% Student interval), and max wins six times.

These are within-design predictions with register flags, static inputs and no explicit time dimension. Cycles in the message graph do not require solving a cyclic timing recurrence in this experiment. The result concerns the choice of pooling in the presence of those arcs. It provides no evidence about state evolution over multiple clock cycles.
\clearpage
\section{Adaptive reductions on OpenSTA labels}\label{sec:enginechoices}
We repeat the within-design comparison using all 13 refreshed designs and the same 44,885 scored nodes as Table~\ref{tab:dag}. The 260-epoch cap, node permutations, optimizer and full-design scaling are shared. GraphSAGE and GAT use eight layers. In the timing DAG model, the reverse sum stays fixed and only the forward reduction changes. We use the power mean and mixture defined in Appendix~\ref{sec:impl}. GraphSAGE has a separate reducer at each layer. The timing model reuses one reducer across all levels.

\begin{table}[!ht]
\centering\small
\caption{OpenSTA with full-design target scales on 13 designs, ten seeds per row. The gap subtracts max within each family and shows the paired 95\% Student interval. Wins count lower errors with max. Parameters include inactive GAT score weights. The last block extends Table~\ref{tab:dag} with two adaptive alternatives.}
\label{tab:enginechoices}
\setlength{\tabcolsep}{4pt}
\begin{tabular}{lllrrrr}\toprule
Family & Reducer & Device & Parameters & MAE & Gap from max & Wins\\\midrule
GraphSAGE & Max & MPS & 104,449 & 0.0437 & --- & --- \\
 & Mean & MPS & 104,449 & 0.0570 & $+0.0133\pm 0.0046$ & 10 \\
 & Sum & MPS & 104,449 & 0.0485 & $+0.0049\pm 0.0021$ & 10 \\
 & PNA & CPU & 195,201 & 0.0538 & $+0.0102\pm 0.0032$ & 10 \\
 & Power mean & CPU & 105,473 & 0.0593 & $+0.0157\pm 0.0020$ & 10 \\
 & Mixture & CPU & 104,481 & 0.0514 & $+0.0078\pm 0.0033$ & 9 \\
GAT & Max & MPS & 75,809 & 0.0489 & --- & --- \\
 & Attention & MPS & 75,809 & 0.0549 & $+0.0059\pm 0.0011$ & 10 \\
Timing DAG & Max & CPU & 54,465 & 0.0384 & --- & --- \\
 & PNA & CPU & 49,281 & 0.0431 & $+0.0047\pm 0.0054$ & 8 \\
 & Mixture & CPU & 54,469 & 0.0510 & $+0.0126\pm 0.0040$ & 10 \\
\bottomrule\end{tabular}
\end{table}

\paragraph{Within-family comparisons.}
Max reduces MAE by 23.35\% relative to mean in GraphSAGE and by 10.8\% relative to attention in GAT. PNA includes max among its statistics, but also transforms other statistics and changes model size. With width 40 in GraphSAGE it has more parameters than the width-64 max variant. With width 44 in the timing model it has fewer. The timing PNA gap is $0.0047\pm0.0054$, with two seeds favoring PNA. In GraphSAGE the fixed reductions and adaptive alternatives also use different numerical backends. Both capacity and numerical sensitivity limit what these comparisons establish about the reductions in isolation.

\paragraph{Can validation recover a competitive choice?}
For each family and seed, we select the lowest validation MSE and read that run's test MAE. The candidates are six GraphSAGE reductions, two GAT reductions, six forward timing reductions and four graph Transformer configurations, respectively. Max wins validation on every seed for GraphSAGE and GAT. Timing validation selects max seven times and PNA three times, yielding MAE 0.03814 versus 0.03840 for fixed max. Transformer validation selects local max eight times and local attention twice, yielding MAE 0.02184 versus 0.02209 for local max. These small differences are descriptive. Validation can match or slightly improve on the fixed choice when all candidates have been trained. Using the recurrence to prioritize a candidate is most useful when training the entire set would be costly.
\clearpage
\section{Neural timing models across libraries and mappings}\label{sec:libraries}
We pair the conventional and max reductions within each architecture on a common set of 15 designs. All four settings use the same design names as the scalar experiment in Section~\ref{sec:scalar}. Unlike the scalar experiment, the neural models see training labels on each design. For the last row we add \op{mem\_ctrl} to the default Nangate45 mapping as a separate size sensitivity check. Its 24,093 nodes account for a third of that graph pool.

\begin{table}[!ht]
\centering\small
\caption{Node-pooled MAE with full-design target scales, averaged over eight seeds. The count is the number of nodes with engine labels before splitting. D denotes a delay target of 50 during mapping. The first four rows share 15 designs. Each entry comes from training within one mapping and library.}
\label{tab:process}
\setlength{\tabcolsep}{3.5pt}
\begin{tabular}{lrrrrrrr}\toprule
 & & \multicolumn{2}{c}{GraphSAGE} & \multicolumn{2}{c}{GAT} & \multicolumn{2}{c}{Timing DAG}\\
Setting & Scored & Mean & Max & Attn. & Max & Mean & Max\\\midrule
Sky130 & 38,641 & 0.0732 & 0.0562 & 0.0672 & 0.0619 & 0.0745 & 0.0442 \\
Nangate45 & 45,659 & 0.0584 & 0.0456 & 0.0571 & 0.0500 & 0.0650 & 0.0395 \\
Nangate45 (D) & 48,226 & 0.0619 & 0.0539 & 0.0629 & 0.0561 & 0.0680 & 0.0504 \\
ASAP7 & 51,057 & 0.0752 & 0.0667 & 0.0780 & 0.0708 & 0.0705 & 0.0500 \\
Nangate45 (16) & 68,310 & 0.0616 & 0.0489 & 0.0621 & 0.0517 & 0.0698 & 0.0385 \\
\bottomrule\end{tabular}
\end{table}

\paragraph{Protocol.}
We use proxy-scaled inputs, full-design target scales, the 60/15/25 node split and validation procedure of Section~\ref{sec:engine}, with a cap of 250 epochs. Each pair shares a numerical backend. GraphSAGE and GAT use Apple MPS on 15 designs and CPU on 16. All timing DAG runs use CPU. We used activation checkpointing for memory-intensive GAT runs. Graphs, fan-in and available labels change with mapping. The scores cannot establish that one technology is easier to model than another.

\paragraph{Variation across settings.}
On the 15-design cohort, the relative error reduction ranges from 11.3\% to 23.3\% for GraphSAGE, 7.9\% to 12.4\% for GAT and 26.0\% to 40.7\% for the timing DAG. Max has lower MAE in 94 of 96 seed pairs. One seed favors GraphSAGE mean on ASAP7 and one favors timing DAG mean on the delay-targeted mapping. These pairs share designs, labels and splits within a setting. Their count describes consistency across runs. It is not a sample size for inference about future designs. Adding \op{mem\_ctrl} preserves the ordering for all three pairs.

\begin{table}[!ht]
\centering\small
\caption{Additional scalar-proxy supervision on mapped circuits. Eight seeds per reduction. The two rows have different architectures, cohorts and training budgets.}
\label{tab:proxyext}
\begin{tabular}{lrrrr}\toprule
Model (designs) & Max & Mean & Sum & Attention\\\midrule
Probe (16) & 0.0242 & 0.0741 & 0.0631 & 0.0452 \\
Timing DAG (13) & 0.0365 & 0.0581 & 0.0476 & 0.0501 \\
\bottomrule\end{tabular}
\end{table}

The topological probe on 16 mapped designs uses the 350-epoch protocol of Appendix~\ref{sec:matched}. The timing DAG on 13 designs uses its original 260-epoch budget. The reference is the same scalar maximum recurrence in both cases. All nodes contribute to the split. Max has lower error than each comparator on every seed within each row. These proxy targets offer a check on a recurrence known by construction. The engine comparison tests the same choice under a different source of labels.
\clearpage
\section{Depth and residuals on learned predictions}\label{sec:depthprofile}
We train six schedules of the width-64 max probe on a separate set of 40-level synthetic timing graphs. Graph seeds start at 7000 for 48 training graphs, 7500 for 12 validation graphs and 8000 for 16 test graphs. The test nodes are identical across model seeds. Each run uses Adam for at most 1,000 epochs with validation checks every ten epochs and patience 200. We retain the best validation checkpoint. The four shorter or topological settings come from existing records. The 16- and 40-round settings use Apple MPS and accumulate gradients over disjoint graphs. The latter comparison holds the backend fixed.

\begin{table}[!ht]
\centering\small
\caption{Independent depth diagnostic, eight seeds per schedule. Overall MAE pools all test nodes. Columns 1, 8 and 16 give mean absolute error at each generator level. The final column averages the eight level means. These training runs are separate from Figure~\ref{fig:reach}A.}
\label{tab:profiles}
\begin{tabular}{lrrrrr}\toprule
Schedule & Overall & 1 & 8 & 16 & 32--39\\\midrule
async & 1.2531 & 0.7108 & 0.9299 & 1.1335 & 1.8396 \\
sync2 & 16.3899 & 0.8752 & 19.6187 & 15.9215 & 24.0351 \\
sync4 & 11.4428 & 0.8148 & 9.6506 & 13.3297 & 15.5153 \\
sync8 & 7.0354 & 0.9595 & 2.1719 & 7.3120 & 10.4721 \\
sync16 & 4.0346 & 0.5684 & 1.1341 & 2.1287 & 8.8544 \\
sync40 & 0.4391 & 0.1417 & 0.3256 & 0.3354 & 0.8527 \\
\bottomrule\end{tabular}
\end{table}

The 40-round model has lower overall error than the topological sweep. A sweep gives access to all predecessors in order, but the trained update can still be inaccurate. A synchronous network can repeatedly transform a node's state. Accuracy need not be the same when both schedules have enough reach.

\paragraph{A nodewise check.}
For each of the eight 16-round and eight 40-round fits we retain the predictions on all 12,942 nodes. For this check we treat the stored single-precision delays as the input and recompute the exact recurrence, local residuals and path bound in double precision. At every node the observed error is at most $B_v$ from Proposition~\ref{prop:res}, to a tolerance of $10^{-8}$. This amounts to 207,072 evaluations on one shared graph set. The graph, predictions and an independent recomputation script accompany the analysis records.

Averaging the largest error per fit gives 42.37 for 16 rounds and 7.26 for 40 rounds. Averaging the largest bound gives 121.93 and 28.80 respectively. For the 40-round model the mean nodewise bound is 5.76 against MAE 0.44. The gap illustrates the cost of adding absolute residuals without cancellation. The check needs the reference delays and the actual predictions, and does not predict their error before a forward pass.
\clearpage
\section{Neural transfer within the training depth range}\label{sec:withinrange}
We keep \op{dec} (depth 3) and \op{max} (287) in training. Test folds in order are (1) ctrl, i2c, arbiter, adder, (2) router, bar, priority, multiplier, (3) int2float, mem\_ctrl, sin, and (4) cavlc, voter, square. The first two designs of the next fold cyclically form the validation set. We train on the remaining ten or eleven designs. We check disjointness in each fold and test coverage of all 14 interior designs.

\paragraph{Scale, features and schedule.}
Fixed units use the same reference cell delay across all designs. Oracle scaling divides both delays and labels by the design's own true maximum delay. The MLP sees node inputs only, so changing scale affects its labels but supplies no edge features. Level adds the four structural features of Section~\ref{sec:archivedtransfer}. The GNNs use tied weights with either a full topological sweep or eight synchronous rounds. We train on CPU with a cap of 260 epochs, validation every ten epochs and at the final epoch, and patience 220. We normalize MAE by the true critical delay for scoring, average the two seed errors per design, and give each design equal weight.

\begin{table}[!ht]
\centering\small
\caption{Within-range transfer on 14 designs. Both summaries retain all runs. Oracle uses a scale that would be unknown at deployment.}
\label{tab:cv}
\setlength{\tabcolsep}{4pt}
\begin{tabular}{lllrrrrr}\toprule
& & & \multicolumn{2}{c}{Sweep} & \multicolumn{2}{c}{Eight rounds} & \\
Statistic & Scale & Features & Max & Mean & Max & Mean & MLP\\\midrule
Mean & Fixed & none & 322.83 & 0.8576 & 0.3379 & 0.3999 & 1.2342 \\
Median & Fixed & none & 0.2737 & 0.2968 & 0.2311 & 0.2778 & 0.4220 \\
Mean & Fixed & level & 0.2219 & 0.1948 & 0.2151 & 0.2758 & 0.9514 \\
Median & Fixed & level & 0.1113 & 0.1547 & 0.1864 & 0.1727 & 0.5091 \\
Mean & Oracle & none & 0.2279 & 0.2362 & 0.2234 & 0.2550 & 0.2339 \\
Median & Oracle & none & 0.2098 & 0.2199 & 0.2025 & 0.2308 & 0.2168 \\
Mean & Oracle & level & 0.0714 & 0.0799 & 0.0697 & 0.1012 & 0.1329 \\
Median & Oracle & level & 0.0608 & 0.0657 & 0.0478 & 0.0797 & 0.0898 \\
\bottomrule\end{tabular}
\end{table}

\paragraph{Matched path-length regression.}
For Table~\ref{tab:levels}, we repeat the full max scalar fit from Section~\ref{sec:scalar} with unit edge increments, using each neural fold's training set. In the extrapolation study we fit on the same 14 training designs as the neural models. This control uses topology at inference. Its slope converts level into fixed timing units. Since it has no tunable hyperparameters, we keep the validation designs unused. We pool training nodes when fitting the slope and average test errors equally across designs.

\paragraph{Paired design counts.}
Comparing the scalar with the neural models in Table~\ref{tab:levels} gives six wins against the max sweep and eight against the mean sweep. It wins seven times against eight rounds of max, eight against eight rounds of mean and eleven against the MLP. A win compares one scalar error to a two-seed mean on that same test design. Folds have overlapping training sets.

\paragraph{Instability inside the depth range.}
The fixed-scale sweep with max and no level encoding produces errors of 9,025.15 and 0.12 on \op{square}. The first run dominates the macro-average of 322.83. A normalized error can exceed one because the regressor is unconstrained. We inspected the median after observing large errors. It describes a typical design but hides the severity of failures. With level encoding and fixed units, sweep max has a smaller median than sweep mean (0.1113 versus 0.1547), a larger average (0.2219 versus 0.1948), and lower error on just five of 14 designs. Thus a strong within-design ranking does not give a reliable ordering on unseen designs even when depths overlap.
\clearpage
\section{Neural extrapolation beyond the training depths}\label{sec:neuraldeep}
We train on the 14 AIGs used in the archived transfer split and validate on \op{int2float} and \op{ctrl}. The maximum training depth is 287. We test separately on \op{log2} (444), \op{div} (4,372) and \op{sqrt} (5,058). The two scale choices, two feature sets and five predictors are the same as in Appendix~\ref{sec:withinrange}. We use six seeds and up to 280 epochs per setting. Each trained model sees the same three test designs. Training and checkpoint selection use only the training and validation designs.

\begin{table}[!ht]
\centering\small
\caption{Mean over six seeds of MAE divided by the test design's critical delay. Each row compares five learned predictors. The oracle scale uses a label-derived quantity at test time. The level features themselves depend only on topology.}
\label{tab:neuraldeep}
\setlength{\tabcolsep}{4pt}
\begin{tabular}{lllrrrrr}\toprule
& & & \multicolumn{2}{c}{Sweep} & \multicolumn{2}{c}{Eight rounds} & \\
Design & Scale & Features & Max & Mean & Max & Mean & MLP\\\midrule
log2 & Fixed & none & 0.1679 & 0.8640 & 0.2287 & 0.2142 & 0.2739 \\
div & Fixed & none & 0.4641 & 0.4909 & 0.4774 & 0.4757 & 0.4848 \\
sqrt & Fixed & none & 0.4921 & 329.93 & 0.5024 & 0.4979 & 0.5121 \\
log2 & Fixed & level & 0.0932 & 0.1473 & 0.1187 & 0.0943 & 0.1405 \\
div & Fixed & level & 0.4216 & 0.4201 & 0.4345 & 0.4267 & 0.4495 \\
sqrt & Fixed & level & 0.4568 & 1.5303 & 0.4685 & 0.4622 & 0.4825 \\
log2 & Oracle & none & 0.2376 & 0.2240 & 0.2161 & 0.1826 & 0.2183 \\
div & Oracle & none & 0.2615 & 0.2712 & 0.2602 & 0.2310 & 0.2736 \\
sqrt & Oracle & none & 0.2605 & 0.2747 & 0.2862 & 0.3001 & 0.2756 \\
log2 & Oracle & level & 0.0291 & 0.0573 & 0.0211 & 0.0198 & 0.0403 \\
div & Oracle & level & 0.0828 & 0.1037 & 0.1014 & 0.0463 & 0.0680 \\
sqrt & Oracle & level & 0.0808 & 0.1357 & 0.0946 & 0.0584 & 0.0705 \\
\bottomrule\end{tabular}
\end{table}

\paragraph{What a relative target conceals.}
With the oracle scale and level features, eight rounds with mean pooling give the lowest average error on each of the three designs. On \op{div} the score is 0.0463, compared with 0.4267 in fixed units. The simple relative-level baseline of Section~\ref{sec:archivedtransfer} scores 0.00346 on that design. Both the baseline and the oracle model estimate position along a normalized path. Neither result explains how to infer the missing critical delay at deployment.

In fixed units the calibrated level predictor in Table~\ref{tab:levels} has lower mean error than any of the five neural models with level features on each deeper design. The advantage is small on \op{log2} and large on \op{div} and \op{sqrt}. The labels here are derived from the AIG delay proxy. A similar ranking for unseen OpenSTA designs would require a separate test.

\paragraph{Large errors are schedule dependent.}
On \op{sqrt}, the fixed-unit mean sweep without level features has a median error of 0.5029 across seeds. One run reaches 1,975.65, bringing the mean to 329.93. The corresponding eight-round mean model has average error 0.4979. The two schedules expose a trade-off. A full sweep provides distant inputs, but also repeatedly applies an unconstrained learned update. A shallow network can avoid some extreme errors while still missing the relevant paths. The experiments do not identify a single cause of the large predictions.

\paragraph{Scope.}
The within-range and extrapolation tests differ in training designs, held-out circuits and training budgets. The separate protocols prevent a failure on a very deep circuit from standing in for a test of all unseen designs. Their numerical difference cannot isolate a causal effect of depth.
\clearpage
\section{How target scaling affects the timing comparison}\label{sec:scales}
For design $g$, let $L_g$ contain all nodes with an engine label and $T_g$ its training subset. Write $s_g(S)=\max_{v\in S} y_v$. Our two conventions predict $y_v/s_g(T_g)$ and $y_v/s_g(L_g)$, respectively. Scaling labels by $s_g(L_g)$ gives access to a statistic of the entire target distribution during fitting. Standardizing the pooled training labels afterward cannot in general remove a different divisor for each design. By contrast, dividing absolute prediction errors by the test maximum only at evaluation time, as in Section~\ref{sec:scalar}, leaves fitting unchanged.

\begin{table}[!ht]
\centering\small
\caption{Audit of full-design target scales. A case is one design and split. Val and Test count cases where the maximum occurs only in that partition. Ratio is the largest $s_g(L_g)/s_g(T_g)$. Share averages the fraction of scored test nodes in the three largest test subsets per split.}
\label{tab:scales}
\begin{tabular}{lrrrrr}\toprule
Setting & Cases & Val & Test & Ratio & Share\\\midrule
Nangate45 (13) & 130 & 16 & 25 & 1.136 & 69.5\% \\
Nangate45 (15) & 120 & 14 & 20 & 1.136 & 68.3\% \\
Nangate45 (D) & 120 & 14 & 29 & 1.099 & 65.2\% \\
Sky130 & 120 & 15 & 27 & 1.203 & 69.0\% \\
ASAP7 & 120 & 19 & 26 & 1.211 & 70.0\% \\
\bottomrule\end{tabular}
\end{table}

The maximum exceeds the training maximum in 41 of 130 cases on 13 designs. Across the four matched 15-design settings it does so in 164 of 480 cases, with 102 maxima confined to test nodes. These are counts of changes to the divisor. They do not measure the change in predictive error. Because a few large circuits contribute most of the nodes, a lower pooled error can coexist with a higher error on several smaller designs.

\paragraph{Refitting the timing DAG.}
We cap training at 260 epochs, validating every ten epochs and at the end. At regular checks we stop after more than 65 epochs without improvement. We reran the four forward reducers of Table~\ref{tab:dag} using training-only scales on the same 13 designs, with identical split seeds, validation protocol and epoch caps. We then added Dual, keeping all 64 message coordinates and the same ten seeds. All 50 fits used a single CPU thread each. We score predictions in units of each training maximum, first pooling test nodes and then giving each design equal weight. Neither statistic uses the held-out maximum. The comparison is post hoc.

\begin{table}[!ht]
\centering\small
\caption{Timing DAG with a fixed reverse sum and variable forward reduction. Full-design target scales on 13 designs, ten seeds. Half-width gives the 95\% Student interval radius. Gaps subtract max. Wins favor max. Signed-rank probabilities are unadjusted.}
\label{tab:dag}
\begin{tabular}{lrrrrr}\toprule
Forward reduction & MAE & Half-width & $\Delta$ & Wins & $p$\\\midrule
Max & 0.0384 & 0.0017 & --- & --- & --- \\
Mean & 0.0644 & 0.0043 & +0.0261 & 10 & 0.0020 \\
Sum & 0.0503 & 0.0022 & +0.0119 & 10 & 0.0020 \\
Attention & 0.0538 & 0.0042 & +0.0154 & 10 & 0.0020 \\
\bottomrule\end{tabular}
\end{table}

With full-design scales, max reduces MAE by 40.4\% relative to mean, 23.6\% relative to sum and 28.6\% relative to attention (Holm-adjusted $p=0.00586$ each). Seed zero used two CPU threads. The other nine used one, giving respective MAEs of 0.0379, 0.0626, 0.0502 and 0.0535 for max, mean, sum and attention.

\paragraph{Protocol boundary.}
The Transformer, adaptive, sequential and multi-library neural comparisons retain full-design scales. Their rankings under training-only scales remain open. In particular the 15-design experiments fit a different model for each library and mapping. Their results cannot establish cross-library generalization.

\paragraph{Circuit preparation.}
We mapped additional circuits using Yosys and ABC. Sky130 uses a filtered cell set for mapping and the full library for timing. For these combinational OpenSTA runs we set a virtual clock and zero input and output delays, omit extracted parasitics and take the largest value in the first arrival record per matched output pin.
\clearpage
\section{Which circuits drive the timing result?}\label{sec:designdetail}
Table~\ref{tab:trainscale} summarizes predictions in two ways. For seed $s$, let $e_{gs}$ be MAE on the scored test nodes of design $g$ and $n_{gs}$ their count. For $G$ designs the two errors are
\[
 E_{\rm pool}(s)=\frac{\sum_g n_{gs}e_{gs}}{\sum_g n_{gs}},
 \qquad E_{\rm design}(s)=\frac{1}{G}\sum_g e_{gs}.
\]
Both statistics use the same predictions, in units of each design's training maximum. We average each statistic over seeds. Table~\ref{tab:traindesign} shows the corresponding design means. The rounded counts describe the weights. We use the actual counts in each split to calculate the pooled errors.

\begin{table}[!ht]
\centering\small
\caption{Timing DAG with training-only scales. Counts and MAEs are means across ten splits. Bold marks the lowest mean per design before rounding. Each design also supplies training labels.}
\label{tab:traindesign}
\begin{tabular}{lrrrrrr}\toprule
Design & Test nodes & Max & Mean & Sum & Attention & Dual\\\midrule
multiplier & 3365.7 & \textbf{0.0452} & 0.0547 & 0.0574 & 0.0598 & 0.0484 \\
square & 2784.8 & \textbf{0.0178} & 0.0246 & 0.0252 & 0.0249 & 0.0196 \\
arbiter & 1649.9 & 0.0145 & 0.1585 & 0.0363 & 0.0175 & \textbf{0.0145} \\
voter & 1459.7 & 0.0350 & \textbf{0.0295} & 0.0369 & 0.0457 & 0.0339 \\
sin & 768.6 & \textbf{0.0401} & 0.0650 & 0.0829 & 0.0797 & 0.0427 \\
max & 383.4 & 0.0765 & \textbf{0.0650} & 0.0655 & 0.1634 & 0.0690 \\
bar & 349.2 & 0.0964 & 0.0797 & \textbf{0.0765} & 0.1188 & 0.0848 \\
adder & 167.7 & 0.1004 & 0.1760 & 0.1530 & 0.1777 & \textbf{0.0843} \\
cavlc & 93.5 & 0.1686 & 0.1327 & \textbf{0.1273} & 0.1579 & 0.1649 \\
priority & 84.4 & 0.1230 & 0.1804 & 0.1438 & 0.1376 & \textbf{0.0708} \\
dec & 74.0 & 0.0404 & 0.0380 & \textbf{0.0323} & 0.0404 & 0.0337 \\
int2float & 30.9 & 0.1523 & 0.1245 & 0.1264 & \textbf{0.1188} & 0.1532 \\
ctrl & 17.4 & 0.1409 & 0.1859 & 0.1419 & 0.1805 & \textbf{0.1332} \\

\bottomrule\end{tabular}
\end{table}

\paragraph{What changes with weighting?}
Max beats mean on the pooled score for all ten seeds but has lower seed-averaged error on only seven of 13 designs. It performs well on the two largest designs and has a large advantage on \op{arbiter}. Dual beats max on nine designs. The paired gap (Dual minus max) is $+0.0001\pm0.0020$ for pooled nodes and $-0.0075\pm0.0072$ for equal design weights. These are exploratory Student intervals over ten seeds. The latter comparison has unadjusted two-sided signed-rank $p=0.0645$. We see no basis for a universal ranking.

\paragraph{A preprocessing check.}
In split 2 we added $10^5$ to every scored test target before running the training-scale preprocessing again. The model inputs, split masks and standardized training and validation targets remained bitwise identical. This checks the input pipeline used for the refits. The neural comparisons identified as full-design experiments retain their original preprocessing.

\paragraph{An additional validation check.}
We select the lowest pooled validation MSE within each seed from the five training-scale fits. This selects Dual six times and max four times, with mean pooled MAE 0.0371 and mean equally weighted MAE 0.0740. Test labels play no role in the selection. This retrospective search chooses a single reducer across designs. Selecting the lowest test error separately in each row of Table~\ref{tab:traindesign} would use information unavailable during model selection.

\clearpage
\begin{thebibliography}{15}
\providecommand{\natexlab}[1]{#1}
\providecommand{\url}[1]{\texttt{#1}}
\expandafter\ifx\csname urlstyle\endcsname\relax
  \providecommand{\doi}[1]{doi: #1}\else
  \providecommand{\doi}{doi: \begingroup \urlstyle{rm}\Url}\fi

\bibitem[Amar{\'u} et~al.(2015)Amar{\'u}, Gaillardon, and
  De~Micheli]{amaru2015epfl}
Luca Amar{\'u}, Pierre-Emmanuel Gaillardon, and Giovanni De~Micheli.
\newblock The {EPFL} combinational benchmark suite.
\newblock In \emph{International Workshop on Logic \& Synthesis (IWLS)}, 2015.

\bibitem[Clark et~al.(2016)Clark, Vashishtha, Shifren, Gujja, Sinha, Cline,
  Ramamurthy, and Yeric]{clark2016asap7}
Lawrence~T. Clark, Vinay Vashishtha, Lucian Shifren, Aditya Gujja, Saurabh
  Sinha, Brian Cline, Chandarasekaran Ramamurthy, and Greg Yeric.
\newblock {ASAP7}: A 7-nm {FinFET} predictive process design kit.
\newblock \emph{Microelectronics Journal}, 53:\penalty0 105--115, 2016.

\bibitem[Corso et~al.(2020)Corso, Cavalleri, Beaini, Li{\`o}, and
  Veli{\v{c}}kovi{\'c}]{corso2020pna}
Gabriele Corso, Luca Cavalleri, Dominique Beaini, Pietro Li{\`o}, and Petar
  Veli{\v{c}}kovi{\'c}.
\newblock Principal neighbourhood aggregation for graph nets.
\newblock In \emph{Advances in Neural Information Processing Systems
  (NeurIPS)}, 2020.

\bibitem[Dudzik and Veli{\v{c}}kovi{\'c}(2022)]{dudzik2022dp}
Andrew Dudzik and Petar Veli{\v{c}}kovi{\'c}.
\newblock Graph neural networks are dynamic programmers.
\newblock In \emph{Advances in Neural Information Processing Systems
  (NeurIPS)}, 2022.

\bibitem[Guo et~al.(2022)Guo, Liu, Gu, Zhang, Pan, and Lin]{guo2022timing}
Zizheng Guo, Mingjie Liu, Jiaqi Gu, Shuhan Zhang, David~Z. Pan, and Yibo Lin.
\newblock A timing engine inspired graph neural network model for pre-routing
  slack prediction.
\newblock In \emph{Design Automation Conference (DAC)}, 2022.

\bibitem[Hamilton et~al.(2017)Hamilton, Ying, and
  Leskovec]{hamilton2017graphsage}
William~L. Hamilton, Rex Ying, and Jure Leskovec.
\newblock Inductive representation learning on large graphs.
\newblock In \emph{Advances in Neural Information Processing Systems
  (NeurIPS)}, 2017.

\bibitem[Katharopoulos et~al.(2020)Katharopoulos, Vyas, Pappas, and
  Fleuret]{katharopoulos2020transformers}
Angelos Katharopoulos, Apoorv Vyas, Nikolaos Pappas, and Fran{\c{c}}ois
  Fleuret.
\newblock Transformers are {RNN}s: Fast autoregressive transformers with linear
  attention.
\newblock In \emph{International Conference on Machine Learning (ICML)}, 2020.

\bibitem[Li et~al.(2022)Li, Khan, Shi, Wang, Huang, and Xu]{li2022deepgate}
Min Li, Sadaf Khan, Zhengyuan Shi, Naixing Wang, Yu~Huang, and Qiang Xu.
\newblock {DeepGate}: Learning neural representations of logic gates.
\newblock In \emph{Design Automation Conference (DAC)}, 2022.

\bibitem[Parker and McCluskey(1975)]{parker1975probabilistic}
Kenneth~P. Parker and Edward~J. McCluskey.
\newblock Probabilistic treatment of general combinational networks.
\newblock \emph{IEEE Transactions on Computers}, C-24\penalty0 (6):\penalty0
  668--670, 1975.

\bibitem[Pellegrini et~al.(2021)Pellegrini, Tibo, Frasconi, Passerini, and
  Jaeger]{pellegrini2021laf}
Giovanni Pellegrini, Alessandro Tibo, Paolo Frasconi, Andrea Passerini, and
  Manfred Jaeger.
\newblock Learning aggregation functions.
\newblock In \emph{International Joint Conference on Artificial Intelligence
  (IJCAI)}, 2021.

\bibitem[Ramp{\'a}{\v{s}}ek et~al.(2022)Ramp{\'a}{\v{s}}ek, Galkin, Dwivedi,
  Luu, Wolf, and Beaini]{rampasek2022gps}
Ladislav Ramp{\'a}{\v{s}}ek, Michael Galkin, Vijay~Prakash Dwivedi, Anh~Tuan
  Luu, Guy Wolf, and Dominique Beaini.
\newblock Recipe for a general, powerful, scalable graph transformer.
\newblock In \emph{Advances in Neural Information Processing Systems
  (NeurIPS)}, 2022.

\bibitem[Veli{\v{c}}kovi{\'c} et~al.(2018)Veli{\v{c}}kovi{\'c}, Cucurull,
  Casanova, Romero, Li{\`o}, and Bengio]{velickovic2018gat}
Petar Veli{\v{c}}kovi{\'c}, Guillem Cucurull, Arantxa Casanova, Adriana Romero,
  Pietro Li{\`o}, and Yoshua Bengio.
\newblock Graph attention networks.
\newblock In \emph{International Conference on Learning Representations
  (ICLR)}, 2018.

\bibitem[Xu et~al.(2019)Xu, Hu, Leskovec, and Jegelka]{xu2019gin}
Keyulu Xu, Weihua Hu, Jure Leskovec, and Stefanie Jegelka.
\newblock How powerful are graph neural networks?
\newblock In \emph{International Conference on Learning Representations
  (ICLR)}, 2019.

\bibitem[Xu et~al.(2020)Xu, Li, Zhang, Du, Kawarabayashi, and
  Jegelka]{xu2020what}
Keyulu Xu, Jingling Li, Mozhi Zhang, Simon~S. Du, Ken-ichi Kawarabayashi, and
  Stefanie Jegelka.
\newblock What can neural networks reason about?
\newblock In \emph{International Conference on Learning Representations
  (ICLR)}, 2020.

\bibitem[Xu et~al.(2021)Xu, Zhang, Li, Du, Kawarabayashi, and
  Jegelka]{xu2021extrapolate}
Keyulu Xu, Mozhi Zhang, Jingling Li, Simon~S. Du, Ken-ichi Kawarabayashi, and
  Stefanie Jegelka.
\newblock How neural networks extrapolate: From feedforward to graph neural
  networks.
\newblock In \emph{International Conference on Learning Representations
  (ICLR)}, 2021.

\end{thebibliography}
\end{document}